\documentclass[letterpaper, 10 pt, conference]{ieeeconf}  

\IEEEoverridecommandlockouts                              

\usepackage{color} 
\usepackage{indentfirst}
\usepackage{multirow}
\usepackage{bbm, mathtools}
\usepackage{cite}
\usepackage{amsmath}
\usepackage{booktabs}
\usepackage{amssymb}
\usepackage{threeparttable}

\title{\LARGE \bf
Adapting SAM2 for Video Amodal Segmentation with Self-Guided Temporal Propagation}

\author{Eunjin Son and Sang Jun Lee*
\thanks{Eunjin Son and Sang Jun Lee are with Jeonbuk National University, Jeonju 54896, Korea (e-mail: eunjinson@jbnu.ac.kr; sj.lee@jbnu.ac.kr).}
}

\begin{document}

\maketitle
\thispagestyle{empty}
\pagestyle{empty}

\begin{abstract}
Video amodal segmentation (VAS) predicts the complete shape of a target object, including occluded regions.
This task is inherently challenging because amodal perception is ill-posed with multiple plausible solutions and under-constrained when observable cues are limited.
Existing methods often rely on frame-wise additional inputs to supplement insufficient visual evidence.
However, these requirements limit practicality by tying the model's inference process to these auxiliary inputs.
In this paper, we propose SAMVAS, a SAM2-based VAS framework.
By leveraging its tracking-based design, our method maintains the target across frames using only an initial prompt.
To adapt SAM2 to amodal segmentation, we further introduce visibility-guided memory selection and self-prompt propagation strategies.
By filtering unreliable memory features and adaptively updating target locations, our framework achieves self-guided temporal propagation across complex changes in position and shape.
We evaluate SAMVAS on synthetic and real-world VAS datasets.
Experimental results show that our approach consistently outperforms existing methods and demonstrates the effectiveness of adapting SAM2 to amodal perception.

\end{abstract}

\section{Introduction}

Humans can imagine the complete shape of an object even when parts of it are occluded by other objects.
This fundamental capability of human vision, known as amodal perception, enables humans to infer the complete object structure from limited visual evidence.
In computer vision, substantial progress has been achieved in recognizing visible object parts, with deep learning~\cite{kirillov2023segment,zhou2023zegclip,hatamizadeh2025mambavision}.
However, restricting perception to visible regions limits scene understanding, potentially degrading downstream performance.
Amodal segmentation addresses this limitation by predicting the complete object mask, including both visible and occluded regions.
This holistic representation is particularly valuable for autonomous driving and robotic systems, as complete understanding of objects facilitates reliable perception and planning in complex environments.
Therefore, amodal segmentation is an important step toward more complete scene understanding in real-world applications.

\begin{figure}
\centering{\includegraphics[width=\linewidth]{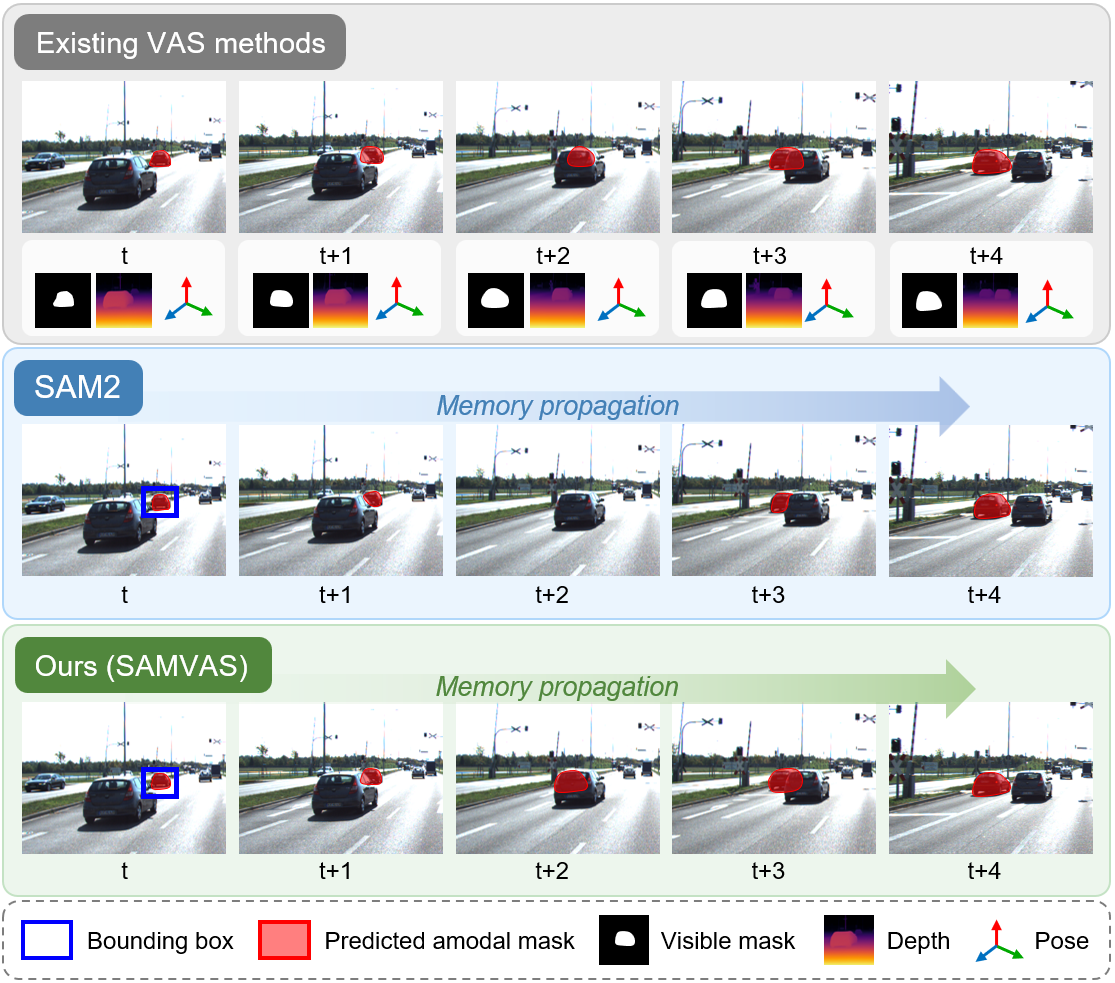}}
   \caption{Comparison of existing VAS methods, SAM2 and SAMVAS. Unlike existing VAS methods requiring frame-wise auxiliary inputs, SAMVAS adapts SAM2 to propagate the target using only an initial prompt, enabling amodal prediction under severe occlusion.}
    \label{fig:fig1}
\end{figure}

However, amodal segmentation is inherently challenging.
First, inferring unobserved regions is an ill-posed problem, as there can be multiple plausible solutions for the occluded parts.
This ambiguity becomes more pronounced when object position and shape change over time, since the observed evidence and plausible completions vary across frames.
To address this challenge, recent works~\cite{ozguroglu2024pix2gestalt,ao2025open,xu2024amodal,chen2025using,lee2026tuning} have adopted diffusion foundation models for amodal segmentation.
By leveraging the strong generative priors of diffusion models, these approaches can infer plausible content for occluded regions.
However, the iterative denoising process introduces considerable computational overhead for mask prediction, limiting efficiency in practical applications.
In addition, their stochastic generation process can produce multiple plausible outputs for the same input, often requiring repeated sampling to select a favorable prediction.

Second, estimating occluded regions remains an under-constrained challenge because the model must infer hidden structures exclusively from visible evidence.
Appearance cues alone are insufficient to recover the full object shape, particularly under severe occlusion where only a fraction of the target remains observable.
This lack of information limits the network's ability to infer hidden structures, often causing it to lose track of the target object.
To compensate for such limitations, existing methods rely on additional inputs beyond RGB images.
Specifically, they require frame-wise auxiliary inputs such as visible masks~\cite{yao2022self,chen2025using}, optical flow~\cite{yao2022self}, camera poses~\cite{fan2023rethinking}, or depth information~\cite{chen2025using}.
While these cues provide useful photometric or geometric information for inferring occluded regions, obtaining them often requires off-the-shelf models.
This makes the inference process dependent on auxiliary inputs beyond the video itself, thereby limiting practical applicability.

In this paper, we propose SAMVAS, a video amodal segmentation (VAS) framework designed to address the inherent challenges of amodal prediction in videos.
To this end, we build upon the Segment Anything Model (SAM) framework.
Specifically, we adopt SAM2~\cite{ravi2025sam}, a promptable video segmentation model that propagates target information across frames through a memory system.
Its tracking-based design preserves target identity over time, which makes SAM2 a suitable foundation for video segmentation without frame-wise auxiliary inputs.
As illustrated in Fig.~\ref{fig:fig1}, this framework effectively propagates the target across frames using only the initial prompt and previously accumulated temporal information.
However, SAM2 is fundamentally designed for modal segmentation and remains biased toward visible-region prediction, failing to maintain the target when it becomes fully occluded.
This behavior conflicts with the objective of amodal segmentation, where the full object shape must still be inferred under complete occlusion.

To effectively adapt SAM2 to VAS, we introduce two key components: visibility-guided memory selection (VGMS) and self-prompt propagation (SPP).
VGMS replaces SAM2’s object presence prediction with visibility ratio estimation and uses the predicted visibility score together with mask quality to select reliable temporal memories.
This helps retain useful temporal context for tracking the target across frames while filtering low-quality memories from severely occluded frames.
In addition, SPP updates the prompt at each frame from the preceding amodal prediction.
By propagating the spatial extent of the previous prediction, SPP updates the current target prompt while reducing sensitivity to prediction errors and shape changes over time.
These components form a self-guided temporal propagation strategy based on the model's own predictions.
Consequently, SAMVAS mitigates the inherent modal bias of SAM2, enabling robust target tracking from only an initial prompt.
We evaluate SAMVAS on both synthetic and real-world VAS benchmarks.
Experimental results show that our approach effectively adapts SAM2 to amodal perception and outperforms existing methods.
In particular, SAMVAS achieves stable target tracking under severe occlusion and visually ambiguous scenes without relying on frame-wise auxiliary inputs.
These results demonstrate the effectiveness of our input-efficient design for VAS in complex environments.
To summarize, our main contributions are as follows: 
\begin{itemize}
\item{We propose SAMVAS, an input-efficient VAS framework that adapts SAM2 to amodal perception using only an initial prompt, without requiring frame-wise auxiliary inputs.}
\item{We introduce VGMS and SPP to preserve reliable temporal context and provide adaptive target localization, enabling robust amodal propagation under severe occlusion and temporal changes.}
\item{Experimental results demonstrate that SAMVAS outperforms existing methods on both synthetic and real-world benchmarks, highlighting its robustness in complex environments.}
\end{itemize}

\section{Related works}
\label{sec:related}

\subsection{Amodal segmentation}
Previous works in computer vision have traditionally focused on recognizing the visible regions of objects.
However, real-world scenes often contain occlusions, motivating amodal perception for complete object understanding.
Li \MakeLowercase{\textit{et al.}}~\cite{li2016amodal} proposed a pioneering framework for amodal instance segmentation.
They addressed the difficulty of acquiring amodal mask annotations by synthetically generating occlusions to create artificial amodal masks.
Building upon this work, subsequent methods~\cite{tran2022aisformer, back2022unseen,tai2025segment} have further advanced occlusion reasoning.
Recently, several works~\cite{ozguroglu2024pix2gestalt,lee2026tuning,ao2025open,xu2024amodal} have leveraged the generative models for amodal perception.
Ozguroglu \MakeLowercase{\textit{et al.}}~\cite{ozguroglu2024pix2gestalt} proposed a diffusion-based zero-shot framework, and Lee \MakeLowercase{\textit{et al.}}~\cite{lee2026tuning} exploited the occlusion-free bias of diffusion-based inpainting models.
However, such appearance-level generation introduces substantial overhead for mask-only segmentation.
To improve efficiency, Liu \MakeLowercase{\textit{et al.}}~\cite{liu2025towards} adapt SAM~\cite{kirillov2023segment} to zero-shot amodal segmentation by jointly modeling modal and amodal predictions through separate decoders and a fusion mechanism.

However, image-based methods remain less effective in real-world scenarios involving severe occlusion and dynamic objects.
To address these challenges, subsequent works have extended amodal perception from images to videos.
Yao \MakeLowercase{\textit{et al.}}~\cite{yao2022self} proposed a self-supervised VAS framework.
They warp masks across adjacent frames using optical flow to enforce temporal consistency.
Fan \MakeLowercase{\textit{et al.}}~\cite{fan2023rethinking} further incorporate 3D information through a bird’s-eye-view projection.
More recently, Chen \MakeLowercase{\textit{et al.}}~\cite{chen2025using} and Lu \MakeLowercase{\textit{et al.}}~\cite{lu2025taco} proposed diffusion-based frameworks conditioned on per-frame depth maps or visible masks.
Despite these advances, existing methods still depend on external information beyond the video itself, including visible masks and 3D geometric cues.
In contrast, our approach uses only an RGB video and a prompt provided in a single frame, making it more practical when auxiliary cues are unavailable or unreliable.

\subsection{Promptable segmentation models}
SAM~\cite{kirillov2023segment} is a powerful foundation model for promptable image segmentation, demonstrating strong generalization across diverse domains such as medical~\cite{li2025moe,griebel2025segment} and remote sensing images~\cite{ma2024sam,yao2025remotesam}.
Building upon SAM, SAM2~\cite{ravi2025sam} extends this capability to videos through a memory mechanism, supporting temporally consistent segmentation across frames~\cite{yang2023track,ding2025sam2long,videnovic2025distractor,lv2026sam2}.
Given a prompted frame, SAM2 stores previous frame representations in a memory bank and conditions subsequent predictions on the accumulated temporal information.
Recent SAM2-based methods have mainly focused on improving prompt generation~\cite{xu2025unlocking,lv2026sam2} and memory utilization~\cite{yang2024samurai,xu2025samite} for more robust segmentation and tracking.
Yang \MakeLowercase{\textit{et al.}}~\cite{yang2024samurai} incorporate motion modeling based on a Kalman filter to select reliable memories for visual object tracking, while Xu \MakeLowercase{\textit{et al.}}~\cite{xu2025samite} select memory frames according to their similarity to feature- and position-aware anchors.
These approaches reduce error accumulation by maintaining more reliable temporal references.

Despite recent progress, existing SAM2-based methods are designed for modal segmentation, inherently restricting their focus to visible regions.
A critical limitation lies in their object presence scoring mechanisms, which exhibit a strong modal bias by suppressing predictions whenever a target is fully occluded, rather than inferring its hidden shape.
Consequently, these models may lose temporal continuity and fail to track the target during occlusion.
Since VAS requires maintaining target identity and recovering the complete amodal mask despite missing visual evidence, such modal-biased designs are not well suited to this task.
This fundamental mismatch motivates us to adapt SAM2 for reliable target propagation and amodal prediction under severe occlusion.

\section{Methods}

\begin{figure*}
\centering{\includegraphics[width=\linewidth]{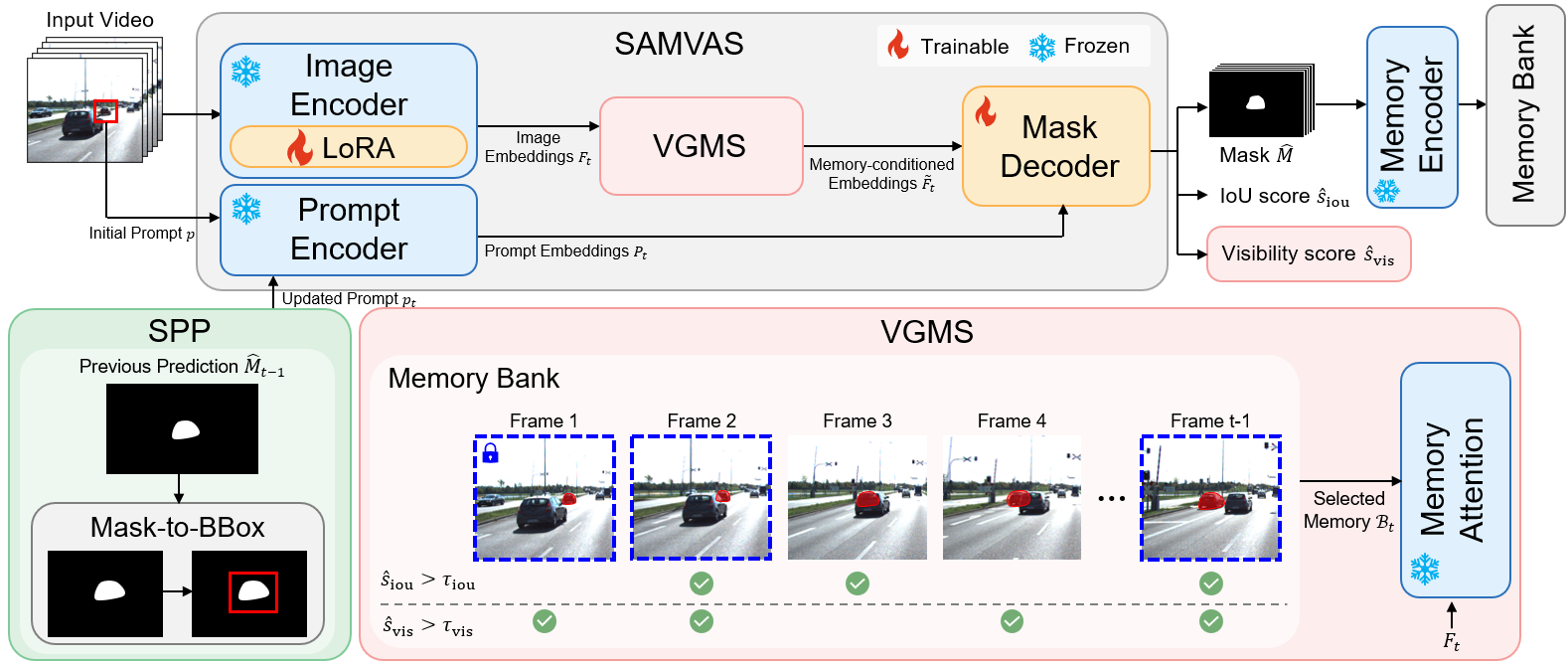}}
   \caption{Overview of SAMVAS. Video frames are encoded and conditioned on selected memories through memory attention. The memory-conditioned features are combined with prompt embeddings in the mask decoder to predict amodal masks, IoU scores, and visibility scores. SPP (green box) updates the prompt from the previous prediction, which is then encoded for the next-frame prediction. VGMS (pink box) selects reliable memories based on IoU and visibility scores, always retaining the first frame, and the selected memories are used by memory attention for subsequent predictions.}
    \label{fig:overview}
\end{figure*}

VAS aims to predict the complete shape of a target object across video frames, including its occluded regions.
Formally, given an input video $I=\{I_t\}_{t=1}^{T}$ and a prompt $p$, our goal is to estimate a sequence of amodal masks $\hat{M}=\{\hat{M}_t\}_{t=1}^{T}$, where $\hat{M}_t$ denotes the target object's amodal mask at frame $t$.

\subsection{Segment Anything Model 2}
To provide a better understanding of our framework, we first briefly describe the SAM2 pipeline.
SAM2 consists of four core components: an image encoder, a prompt encoder, a mask decoder, and a memory system.

\vspace{3pt}
\noindent\textbf{Input encoders.}
SAM2 employs two input encoders: an image encoder and a prompt encoder.
Given a video sequence $I=\{I_t\}_{t=1}^{T}$, SAM2 first extracts image embeddings for each frame using a hierarchical transformer-based image encoder.
Simultaneously, it incorporates user-provided prompts $p$ in the form of points, bounding boxes, or masks, which are encoded into prompt embeddings by a prompt encoder for the prompted frames.
Following the standard setting of SAM2, we provide a bounding box derived from the GT amodal mask only in the first frame to identify and localize the target object.
SAM2 encodes this bounding box using the positional embeddings of its two corner points, specifically the top-left and bottom-right coordinates.

\vspace{3pt}
\noindent\textbf{Mask decoder.}
Let $F_t$ denote the image embedding of frame $t$, and $\tilde{F}_t$ denote its memory-conditioned representation.
The SAM2 mask decoder takes $\tilde{F}_t$, prompt embedding $P_t$ and a set of learnable tokens $Q$ to predict the amodal mask $\hat{M}_t$, an IoU score $\hat{s}_{t,\mathrm{iou}}$, and an object score $\hat{s}_{t,\mathrm{obj}}$:
\begin{equation}
(\hat{M}_t, \hat{s}_{t,\mathrm{iou}}, \hat{s}_{t,\mathrm{obj}}) = \mathrm{MaskDecoder}(\tilde{F}_t, P_t, Q).
\end{equation}
Here, $Q$ consists of learned tokens shared across frames, including the mask, IoU, and object-score tokens.
These tokens interact with the image features through self-attention and cross-attention in the two-way transformer.
The refined mask token is projected to generate the object pointer $o_t$ and then combined with the image embedding to produce $\hat{M}_t$.
In parallel, separate MLP heads predict $\hat{s}_{t,\mathrm{iou}}$ and $\hat{s}_{t,\mathrm{obj}}$, respectively.

\vspace{3pt}
\noindent\textbf{Memory system.}
SAM2 uses memory to condition current predictions on previous frames.
For each frame $t$, the memory encoder combines the image embedding $F_t$ with the predicted mask $\hat{M}_t$ to emphasize the estimated object region and construct a spatial memory feature $E_t$:
\begin{equation}
E_t = \mathrm{MemoryEncoder}(F_t, \hat{M}_t).
\end{equation}
This feature is then stored in the memory bank with the object pointer $o_t$ from the mask decoder, where $E_t$ preserves spatial information about the object and $o_t$ provides a compact representation of its identity.
For subsequent frames, the memory attention module retrieves memories and object pointers to condition the current image feature:
\begin{equation}
\tilde{F}_t = \mathrm{MemoryAttention}(F_t, \mathcal{B}_t),
\end{equation}
where $\mathcal{B}_t$ denotes the selected memory set, consisting of up to $N_{mem}$ pairs $(E_i, o_i)$ from adjacent memories $i$.
Through attention mechanisms with the temporal context, SAM2 produces the memory-conditioned feature $\tilde{F}_t$, which is then passed to the mask decoder for the current-frame prediction.

\subsection{SAMVAS}
To adapt SAM2 for VAS, we build our model upon the pretrained SAM2 and selectively fine-tune its components.
Specifically, we apply Low-Rank Adaptation (LoRA) to the attention layers in all transformer blocks of the image encoder, while keeping the original weights frozen.
The mask decoder is fully fine-tuned, whereas the prompt encoder and memory system remain frozen.
This selective adaptation preserves the pretrained representation of SAM2 while allowing the model to better capture the full amodal extent of objects.
However, SAM2 still exhibits an inherent modal bias and relies heavily on visible evidence, which can limit its ability to propagate the target under severe occlusion.
To overcome this limitation and enable robust amodal tracking, we introduce two key strategies: VGMS and SPP.
An overview of our framework is shown in Fig.~\ref{fig:overview}.

\vspace{3pt}
\noindent\textbf{Visibility-guided memory selection.}
In the original SAM2, the object score $\hat{s}_{t,\mathrm{obj}}$ predicts target presence and is used to suppress mask predictions when the target is considered absent.
This mechanism introduces a strong modal bias by favoring predictions of visible object regions.
Moreover, heavily occluded frames provide limited visible evidence, often leading to unreliable predictions that can degrade temporal memory.
Therefore, we propose VGMS, which replaces object presence prediction with visibility ratio estimation and uses the predicted visibility score to guide memory selection.

Specifically, we introduce a visibility head within the mask decoder to predict the observable proportion of the target object.
A learnable visibility token interacts with the memory-conditioned image embeddings through the two-way transformer, and the refined feature is passed through a three-layer MLP and sigmoid activation to produce $\hat{s}_{t,\mathrm{vis}} \in [0,1]$.
Unlike an object score, $\hat{s}_{t,\mathrm{vis}}$ quantifies how much of the target is observable in the current frame.
We use this score with the predicted IoU to select memories for temporal propagation.

At frame $t$, VGMS evaluates each previous frame $i$ based on its predicted IoU score $\hat{s}_{i,\mathrm{iou}}$ and visibility score $\hat{s}_{i,\mathrm{vis}}$.
Specifically, the memory from frame $i$ is selected only if it satisfies the following condition:
\begin{equation}
\hat{s}_{i,\mathrm{iou}} > \tau_{\mathrm{iou}} \quad \text{and} \quad \hat{s}_{i,\mathrm{vis}} > \tau_{\mathrm{vis}},
\end{equation}
where $\tau_{\mathrm{iou}}$ and $\tau_{\mathrm{vis}}$ denote the corresponding thresholds.
The IoU score reflects predicted mask quality, while the visibility score reflects the amount of directly observable information.
VGMS selects up to $N_{mem}$ frames satisfying the criterion, prioritizing temporal proximity to the current frame.
Notably, the memory of the prompted frame is always retained to preserve the initial target reference, regardless of the filtering criterion.
By jointly considering prediction quality and target visibility, VGMS replaces purely recency-based retrieval with reliability-aware memory selection.
This reduces the influence of uncertain predictions under severe occlusion and supports stable amodal propagation over time.

\vspace{3pt}
\noindent\textbf{Self-prompt propagation.}
A first-frame prompt effectively specifies the target identity, but its spatial cue becomes less informative as the target changes over time.
To adapt to these continuous spatial shifts, we introduce SPP, which updates the prompt in each non-prompted frame using the preceding amodal prediction.
SPP provides an updated spatial cue for each frame instead of depending only on the initial prompt.

Given the preceding prediction $\hat{M}_{t-1}$, we first identify its foreground region as $\mathcal{S}_{t-1} = \{ (x,y) \mid \hat{M}_{t-1}(x,y) > 0 \}$.
The bounding box for frame $t$ is then defined as
\begin{equation}
p_t = \big( \min_{\mathcal{S}_{t-1}} x, \min_{\mathcal{S}_{t-1}} y,  \max_{\mathcal{S}_{t-1}} x,  \max_{\mathcal{S}_{t-1}} y \big).
\end{equation}
This box is encoded by the prompt encoder and used as the current-frame prompt, with its location and extent updated from the previous output.
Importantly, SPP propagates only the approximate spatial extent of the preceding prediction rather than its dense mask.
This preserves useful spatial cues while the object shape is re-estimated from the current visual evidence and temporal memory.
By avoiding direct propagation of the dense mask, SPP reduces over-reliance on the previous output and is more adaptable to errors and temporal changes.
By combining VGMS and SPP, our SAMVAS achieves robust target localization and temporal consistency without additional photometric or geometric cues.

\begin{table*}[t]
    \centering
    \begin{threeparttable}
    \caption{Quantitative comparison with state-of-the-art methods on MOVI-B, MOVI-D, and KITTI}
    \label{tab:tab1}
    \begin{tabular}{l c c c c c c c}
        \toprule
        \multirow{2}{*}{Method} & \multirow{2}{*}{Auxiliary Input} & \multicolumn{2}{c}{MOVI-B} & \multicolumn{2}{c}{MOVI-D} & \multicolumn{2}{c}{KITTI} \\
        \cmidrule(lr){3-4} \cmidrule(lr){5-6} \cmidrule(lr){7-8}
        & & $\mathrm{mIoU}_{\mathrm{full}}$ & $\mathrm{mIoU}_{\mathrm{occ}}$ & $\mathrm{mIoU}_{\mathrm{full}}$ & $\mathrm{mIoU}_{\mathrm{occ}}$ & $\mathrm{mIoU}_{\mathrm{full}}$ & $\mathrm{mIoU}_{\mathrm{occ}}$ \\
        \midrule
        AISFormer~\cite{tran2022aisformer} & BBox & 77.34 & 43.53 & 67.72 & 33.65 & 86.42 & 51.04 \\
        SaVos-sup.~\cite{yao2022self} & Flow, Visible mask & 70.72 & 33.61 & 60.61 & 22.64 & 83.09 & 37.33 \\
        EoRaS~\cite{fan2023rethinking} & Pose & \underline{79.22} & 47.89 &  \underline{69.44} & 36.96 & \underline{87.07} & \underline{52.00} \\
        Diffusion-VAS$^\dagger$~\cite{chen2025using} & Visible mask, Depth & 78.62 &  \underline{55.74} & 63.98 & \underline{43.59} & -  & -  \\
        \midrule
        Ours & Init. BBox & \textbf{85.34} & \textbf{57.82} & \textbf{70.55} & \textbf{45.38} & \textbf{88.43} & \textbf{56.53} \\
        \bottomrule
    \end{tabular}

    \begin{tablenotes}[flushleft]
        \footnotesize
        \item $^\dagger$ Reimplemented under a unified evaluation protocol for fair comparison.
        \item The best result is highlighted in bold, and the second-best result is underlined.
    \end{tablenotes}
    \end{threeparttable}
\end{table*}


\subsection{Loss function}
Following SAM2, we train our model using focal loss, Dice loss, and IoU regression loss, and additionally introduce a visibility regression loss for the proposed visibility head.
The total loss is defined as
\begin{equation}
\mathcal{L} = \lambda_{\mathrm{focal}}\mathcal{L}_{\mathrm{focal}} + \lambda_{\mathrm{dice}}\mathcal{L}_{\mathrm{dice}} + \lambda_{\mathrm{iou}}\mathcal{L}_{\mathrm{iou}} + \lambda_{\mathrm{vis}}\mathcal{L}_{\mathrm{vis}},
\end{equation}
where $\lambda_{\mathrm{focal}}$, $\lambda_{\mathrm{dice}}$, $\lambda_{\mathrm{iou}}$, and $\lambda_{\mathrm{vis}}$ are set to 20, 1, 1, and 1, respectively.
The focal and Dice losses are computed between the predicted and GT amodal masks.
The focal loss uses $\alpha=0.25$ for foreground pixels, $0.75$ for background pixels, and $\gamma=2$ to address foreground-background imbalance, while the soft Dice loss encourages mask overlap with $\epsilon=10^{-6}$.
The predicted IoU score $\hat{s}_{t,\mathrm{iou}}$ is supervised using an L2 loss between the predicted and GT IoU scores, where the target score $s_{t,\mathrm{iou}}$ is computed as the IoU between the predicted and GT amodal masks.

For visibility supervision, let $M_t$ and $V_t$ denote the GT amodal and visible masks at frame $t$, respectively.
The GT visibility score is defined as
\begin{equation}
s_{t,\mathrm{vis}} = \frac{\sum_{x,y} V_t(x,y)}{\sum_{x,y} M_t(x,y)},
\end{equation}
where $s_{t,\mathrm{vis}}$ represents the visible proportion of the target object in the GT amodal mask.
The predicted visibility score $\hat{s}_{t,\mathrm{vis}}$ is supervised using the Smooth L1 loss:
\begin{equation}
\mathcal{L}_{\mathrm{vis}} = \frac{1}{|\mathcal{V}|} \sum_{t\in\mathcal{V}} \operatorname{SmoothL1}(\hat{s}_{t,\mathrm{vis}}, s_{t,\mathrm{vis}}),
\end{equation}
where $\mathcal{V}$ denotes the set of valid annotated frames.

\section{Experiments}

\subsection{Implementation details}
All experiments are conducted on a single NVIDIA RTX 6000 Ada Generation GPU.
We initialize our model with SAM 2.1 Hiera Base+ using a random seed of 42.
Training is performed for 10 epochs using AdamW with an initial learning rate of $1\times10^{-4}$ and a weight decay of 0.1.
For parameter-efficient adaptation, LoRA modules are inserted into the attention blocks of the image encoder with rank $r=64$ and scaling factor $\alpha=128$.
The prompt encoder and memory system remain frozen, while the SAM2 mask decoder is fully fine-tuned.
We set the number of selected memories to $N_{mem}=7$, following SAM2.
All input frames are resized to $512\times512$.
For evaluation, we report mean IoU over the full amodal mask, denoted as $\mathrm{mIoU}_{\mathrm{full}}$, and over the occluded region, denoted as $\mathrm{mIoU}_{\mathrm{occ}}$.
Both metrics are computed only on frames with GT amodal annotations.
For a fair comparison, we evaluate the raw model predictions without any post-processing, and we report the fully supervised variant of SaVos, denoted as SaVos-sup., to align with other fully supervised baselines.

\subsection{Datasets}
We evaluate our model on synthetic and real-world VAS benchmarks, including MOVI-B, MOVI-D, and KITTI.

\vspace{3pt}
\noindent\textbf{MOVI~\cite{greff2022kubric}.}
The MOVI dataset is a synthetic benchmark with multiple objects of varying complexity.
Following previous methods~\cite{fan2023rethinking}, we use MOVI-B and MOVI-D, where the objects stay at fixed positions while the camera follows an object-centric trajectory.
MOVI-B consists of simple geometric shapes, whereas MOVI-D introduces more realistic and richly textured objects with more severe occlusions.
For training, we use 10,494 sequences from MOVI-B and 8,992 sequences from MOVI-D, sampling 12 frames from each sequence.
For evaluation, we use 3,503 and 3,018 sequences from MOVI-B and MOVI-D, respectively.

\vspace{3pt}
\noindent\textbf{KITTI~\cite{geiger2013vision}.}
KITTI is a real-world autonomous driving dataset widely used for various vision tasks, including object detection, segmentation, and depth estimation.
While the original dataset provides only modal annotations, subsequent works~\cite{qi2019amodal,yao2022self} extended it by introducing amodal annotations.
Following Fan \MakeLowercase{\textit{et al.}}~\cite{fan2023rethinking}, we adopt the same split for the fully supervised scenario, which also includes unannotated frames.
The training set contains 905 samples, from which 12 frames are sampled per sequence, while the evaluation set contains 215 samples with different numbers of frames per sequence.
Following prior works, we evaluate only the car category.

\begin{figure*}
\centering{\includegraphics[width=\linewidth]{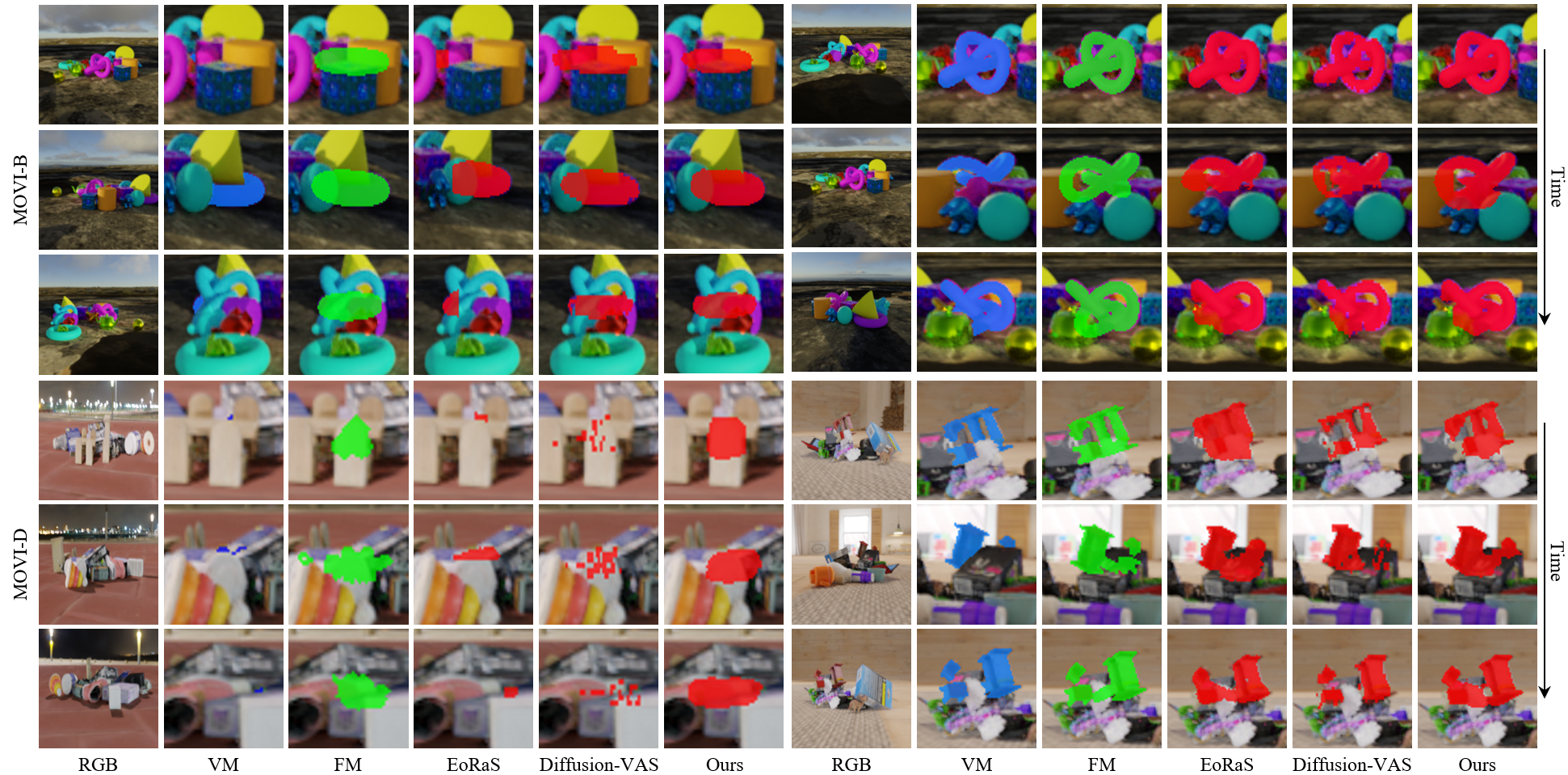}}
   \caption{Qualitative comparison on the MOVI-B and MOVI-D datasets. For each dataset, two different sequences are arranged from left to right, while three frames from each sequence are shown from top to bottom in temporal order. Blue and green indicate the GT visible mask (VM) and full amodal mask (FM), respectively, while red shows the predictions of each model.}
    \label{fig:qual_MOVI}
\end{figure*}

\subsection{Experimental results}
Table~\ref{tab:tab1} presents the quantitative comparison with existing VAS methods.
SAMVAS achieves the best performance across both synthetic and real-world benchmarks.
On the MOVI-B dataset, SAMVAS improves $\mathrm{mIoU}_{\mathrm{full}}$ by 6.12 points over EoRaS and $\mathrm{mIoU}_{\mathrm{occ}}$ by 2.08 points over Diffusion-VAS.
Consistent improvements are also observed on the more challenging MOVI-D dataset, where SAMVAS surpasses Diffusion-VAS by 6.57 points and 1.79 points in $\mathrm{mIoU}_{\mathrm{full}}$ and $\mathrm{mIoU}_{\mathrm{occ}}$, respectively.
On the real-world KITTI benchmark, SAMVAS also outperforms EoRaS, with improvements of 1.36 points and 4.53 points for the full and occluded regions, respectively.
Notably, these improvements are achieved using only an initial bounding box.
In contrast, existing methods rely on frame-wise auxiliary inputs such as visible masks, optical flow, pose, or depth.
These results demonstrate that SAMVAS can achieve reliable amodal prediction through temporal propagation without requiring additional frame-level cues.

Fig.~\ref{fig:qual_MOVI} illustrates a qualitative comparison of EoRaS, Diffusion-VAS, and our proposed SAMVAS across temporal changes on the MOVI-B and MOVI-D datasets.
On MOVI-B, which contains simpler object structures and relatively moderate occlusion, our method shows stable amodal predictions despite continuous temporal shifts in target scale and position.
By leveraging the tracking-based design, our method bridges temporal gaps, preserving the target identity and producing consistent amodal predictions across frames.
This architectural advantage becomes particularly evident on the MOVI-D dataset, where objects have more complex structures and undergo severe occlusions for longer periods.
In extreme scenarios where the target is barely visible throughout the entire sequence, our SAMVAS reasonably predicts both the approximate spatial location and overall extent.
Conversely, previous approaches that depend on frame-wise auxiliary inputs may struggle under such scenarios.
When the target is heavily occluded, these auxiliary cues also provide limited information about the hidden region, which can lead to incomplete predictions or loss of the target.
These results therefore demonstrate that our framework effectively leverages temporal information even when current-frame evidence becomes highly limited, highlighting its advantage in preserving target identity through severe occlusion.

\begin{figure}
\centering{\includegraphics[width=\linewidth]{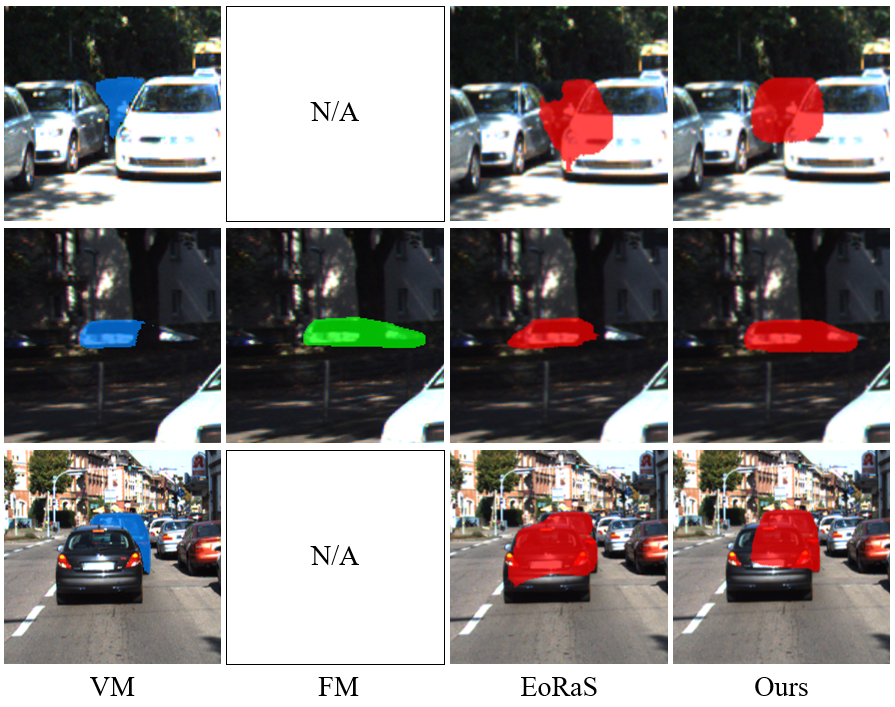}}
   \caption{Qualitative comparison on the KITTI dataset. Blue and green denote the GT visible mask (VM) and GT full amodal mask (FM), respectively, while red indicates the predictions of each method. N/A denotes unavailable amodal annotations.}
    \label{fig:qual_kitti}
\end{figure}

We further provide a qualitative comparison of EoRaS and our SAMVAS on the KITTI dataset.
Unlike synthetic datasets, real-world data includes unconstrained object motion, frequent occlusion by similar objects, and diverse lighting conditions, making target identification more challenging.
As presented in Fig.~\ref{fig:qual_kitti}, EoRaS often confuses the target with nearby objects when the target is occluded by visually similar instances.
It also suffers performance degradation under severe occlusion or poor visibility, where low illumination limits the available visual cues.
In contrast, our proposed method overcomes these visual disruptions, consistently recovering the amodal extent and preserving target identity.
This advantage under limited visual evidence stems from our tracking-based propagation and accumulated temporal information.
It is worth noting that this capability is achieved using only the initial prompt, supported by our self-guided temporal propagation across the entire sequence.
Ultimately, these results highlight the benefit of our input-efficient framework for reliable amodal prediction in real-world scenarios.


\subsection{Ablation studies}
\begin{table}[t]
\centering
\caption{Ablation study of the proposed components in SAMVAS \\
on MOVI-B and MOVI-D}
\label{tab:tab2}
\resizebox{\linewidth}{!}{
\begin{tabular}{c c c c c c c}
\toprule
\multicolumn{2}{c}{VGMS} &
\multirow{2}{*}{SPP} &
\multicolumn{2}{c}{MOVI-B} &
\multicolumn{2}{c}{MOVI-D} \\
\cmidrule(lr){1-2} \cmidrule(lr){4-5} \cmidrule(lr){6-7}
Visibility Head & Memory Selection & & $\mathrm{mIoU}_{\mathrm{full}}$ & $\mathrm{mIoU}_{\mathrm{occ}}$ & $\mathrm{mIoU}_{\mathrm{full}}$ & $\mathrm{mIoU}_{\mathrm{occ}}$ \\
\midrule
 & & & 78.36 & 51.00 & 60.69 & 37.16 \\
\midrule
\checkmark &            &            & 82.81 & 54.64 & 68.10 & 42.88 \\
\checkmark & \checkmark &            & 82.94 & 54.79 & 69.42 & 43.59 \\
\checkmark & \checkmark & \checkmark & \textbf{85.34} & \textbf{57.82} & \textbf{70.55} & \textbf{45.38} \\
\bottomrule
\end{tabular}
}
\end{table}

\begin{figure}
\centering{\includegraphics[width=\linewidth]{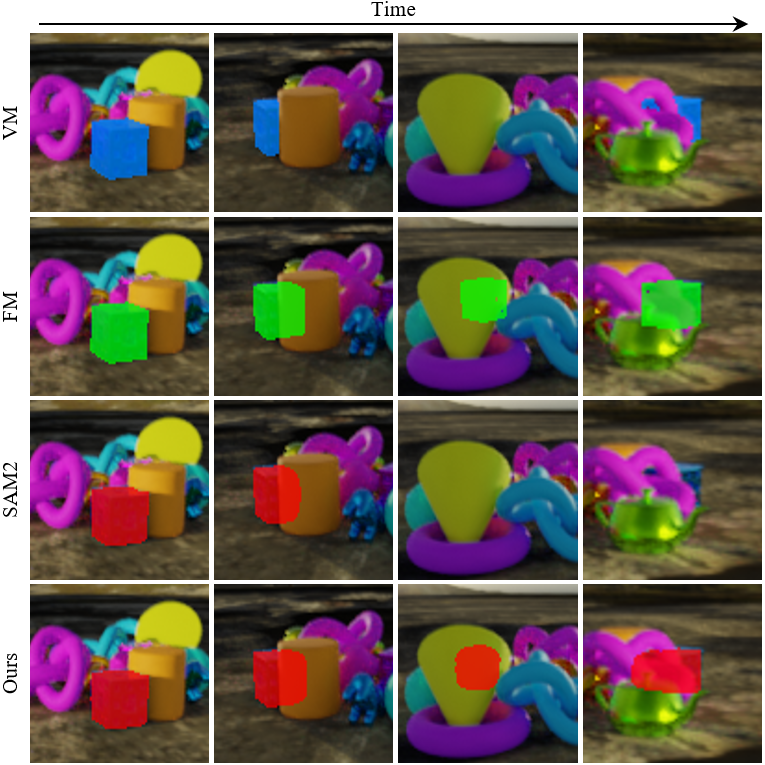}}
   \caption{Qualitative comparison of SAM2 and our SAMVAS on MOVI-B. Blue and green denote the GT visible mask (VM) and GT full amodal mask (FM), respectively, while red indicates the predictions of each method.}
    \label{fig:qual_sam}
\end{figure}

\begin{table}[t]
\centering
\caption{Ablation study on image encoder tuning strategies \\
on MOVI-B}
\label{tab:tab5}
\resizebox{\linewidth}{!}{
\begin{tabular}{lccc}
\toprule
Tuning Strategy  & $\mathrm{mIoU}_{\mathrm{full}}$ & $\mathrm{mIoU}_{\mathrm{occ}}$ & Trainable Params\\
\midrule
Frozen  & 80.81 & 52.36 & 4.2M \\
LoRA Tuning  & \textbf{85.34} & \textbf{57.82}& 8.3M \\
Full Fine-tuning & 84.25 & 56.06  & 73.3M \\
\bottomrule
\end{tabular}
}
\end{table}

\begin{table}[t]
    \centering
    \caption{Ablation study of different VGMS thresholds $\tau_{\mathrm{iou}}$ and $\tau_{\mathrm{vis}}$ \\
    on MOVI-B}
    \label{tab:tab3}
    \begin{tabular}{c c c c}
        \toprule
        $\tau_{\mathrm{iou}}$ & $\tau_{\mathrm{vis}}$ & $\mathrm{mIoU}_{\mathrm{full}}$ & $\mathrm{mIoU}_{\mathrm{occ}}$ \\
        \midrule
        0.3 & 0.5 & 82.87 & 54.72 \\
        0.5 & 0.5 & \textbf{82.94} & \textbf{54.79} \\
        0.7 & 0.5 & 82.76 & 54.63 \\
        0.5 & 0.3 & 82.89 & 54.68 \\
        0.5 & 0.7 & 82.86 & 54.62 \\
        \bottomrule
    \end{tabular}
\end{table}

\begin{table}[t]
    \centering
    \caption{Ablation study of SPP prompt types on MOVI-B}
    \label{tab:tab4}
    \begin{tabular}{l c c}
        \toprule
        SPP prompt type & $\mathrm{mIoU}_{\mathrm{full}}$ & $\mathrm{mIoU}_{\mathrm{occ}}$ \\
        \midrule
        None (w/o SPP) & 82.94 & 54.79 \\
        Dense prompt    & 83.73 &   55.64  \\
        Sparse prompt     & \textbf{85.34} & \textbf{57.82}  \\
        \bottomrule
    \end{tabular}
\end{table}

We conduct ablation studies to comprehensively analyze the proposed method.
We first evaluate the contribution of each proposed component by progressively adding them to the SAM2 baseline, as shown in Table~\ref{tab:tab2}.
Simply fine-tuning SAM2 with amodal supervision yields $\mathrm{mIoU}_{\mathrm{full}}$ of 78.36 and $\mathrm{mIoU}_{\mathrm{occ}}$ of 51.00 on MOVI-B, suggesting that its pretrained visible-region preference is not fully resolved by amodal supervision alone.
The addition of the visibility head improves overall performance by estimating the visible proportion of the target in the current frame.
Incorporating memory selection further increases the gains to 4.58 points in $\mathrm{mIoU}_{\mathrm{full}}$ and 3.79 points in $\mathrm{mIoU}_{\mathrm{occ}}$ over SAM2.
This indicates that visibility estimation becomes more effective when directly used to filter unreliable memory information.
Finally, incorporating SPP achieves the best performance, with $\mathrm{mIoU}_{\mathrm{full}}$ of 85.34 and $\mathrm{mIoU}_{\mathrm{occ}}$ of 57.82.
A similar trend is clearly observed on MOVI-D.
The visibility head provides substantial performance gains over the vanilla SAM2 baseline, and incorporating memory selection as our VGMS further improves $\mathrm{mIoU}_{\mathrm{full}}$ and $\mathrm{mIoU}_{\mathrm{occ}}$ to 69.42 and 43.59, respectively.
With our SPP, the performance further increases to 70.55 and 45.38, which corresponds to significant improvements of 9.86 points and 8.22 points over the SAM2 baseline.

A qualitative comparison in Fig.~\ref{fig:qual_sam} further supports this improvement under occlusion.
Although fine-tuned SAM2 can effectively localize and segment the target when sufficient visible evidence is available, its predictions remain biased toward the visible region.
It often fails to recover the target shape or even loses track of the object under complete occlusion, indicating that amodal supervision alone is insufficient to fully address the modal bias of SAM2.
In contrast, our method preserves the target identity across frames and more reliably recovers its complete amodal shape by leveraging our VGMS and SPP strategies.
These results demonstrate that our SAMVAS effectively adapts the standard SAM2 to VAS through improved memory filtering and target localization.

We first examine different tuning strategies for the image encoder, as shown in Table~\ref{tab:tab5}.
LoRA tuning achieves the best performance while using substantially fewer trainable parameters than full fine-tuning.
The frozen encoder performs notably worse, indicating that some degree of adaptation is necessary for effective amodal prediction.
This suggests that directly reusing the pretrained encoder without adaptation is insufficient to capture the additional cues required for occluded regions.
The performance drop with full fine-tuning may result from excessive modification of the pretrained image representations, whereas LoRA preserves the original encoder knowledge while allowing task-specific adaptation.

We then validate the effects of $\tau_{\mathrm{iou}}$ and $\tau_{\mathrm{vis}}$ in VGMS on MOVI-B.
As shown in Table~\ref{tab:tab3}, the best performance is achieved with $\tau_{\mathrm{iou}}=0.5$ and $\tau_{\mathrm{vis}}=0.5$. Lower thresholds include unreliable memories, whereas overly high thresholds reduce the available memories and provide insufficient context for conditioning.
This indicates that balanced thresholding is effective for selecting informative memories.
Finally, we compare dense and sparse prompts within SPP.
As shown in Table~\ref{tab:tab4}, the bounding box-based sparse prompt consistently outperforms the mask-based dense prompt across all evaluation metrics. 
This result shows that propagating a coarse spatial cue is sufficient for target tracking while allowing the current object shape to be re-estimated from visual evidence and temporal memory.
However, directly propagating the dense mask can impose stronger dependence on the preceding prediction, making the model more sensitive to accumulated errors and temporal shape changes.

\section{CONCLUSIONS}
In this paper, we proposed SAMVAS, a novel SAM2-based framework designed for video amodal segmentation.
To address the inherently ill-posed and under-constrained nature of amodal prediction, we adapt the tracking-based architecture of SAM2 to preserve target identity and exploit accumulated temporal context without relying on frame-wise auxiliary inputs.
Furthermore, we introduce VGMS and SPP, which provide reliable temporal context and adaptive target localization.
Experimental results show that SAMVAS consistently outperforms existing methods on both synthetic and real-world benchmarks.
Notably, these gains are achieved using only a single initial prompt, even under severe occlusion.
This further demonstrates that SAM2 can be effectively adapted for reliable video amodal segmentation in complex environments.

\bibliographystyle{IEEEtran}
\bibliography{reference}

\end{document}